\documentclass[pdflatex,sn-basic,Numbered]{sn-jnl}

\usepackage{graphicx}%
\usepackage{multirow}%
\usepackage{amsmath,amssymb,amsfonts}%
\usepackage{xcolor}%
\usepackage{textcomp}%
\usepackage{booktabs}%
\usepackage{tabularx}%
\usepackage{url}%

\begin{document}

\title[Swin-TransKalman]{Swin-TransKalman: a Kalman-filter decoder for abdominal multi-organ segmentation in CT}

\author[1]{\fnm{Sheng-Wei} \sur{Chan}}
\author[1]{\fnm{Hsin-Jui} \sur{Pan}}
\author[1]{\fnm{Chun-Po} \sur{Shen}}
\author[1]{\fnm{Chia-Min} \sur{Lin}}
\author[1]{\fnm{Yung-Che} \sur{Wang}}
\author*[1]{\fnm{Jen-Shiun} \sur{Chiang}}\email{chiang@mail.tku.edu.tw}

\affil*[1]{\orgdiv{Department of Electrical and Computer Engineering}, \orgname{Tamkang University}, \orgaddress{\city{New Taipei City}, \country{Taiwan}}}

\abstract{U-shaped segmentation networks merge encoder skip features into the decoder by concatenation, without estimating how reliable each source is. We propose Swin-TransKalman (Swin-TK), which replaces the five concatenation blocks of the SwinUNETR decoder with Kalman-filter fusion blocks. Each block carries a feature state and a per-voxel, per-channel variance from coarse to fine scales. It treats the skip features as a noisy measurement with a learned noise level and fuses them with the state through a Kalman gain, and the final variance gives an uncertainty map. Both models were trained with the same nnU-Net-style settings (Swin-TK also with deep supervision and an uncertainty loss) and compared by five-fold cross-validation on 50 labelled abdominal computed tomography (CT) scans from FLARE22 (13 organs). Swin-TK increased the mean Dice similarity coefficient (DSC) from 0.8649 to 0.8750 (+1.01 percentage points; 95\% confidence interval 0.53 to 1.58; Wilcoxon p = 0.0002) and the mean normalized surface Dice from 0.8917 to 0.9043, with 1\% more parameters and similar FLOPs. The DSC was higher in 35 of 50 cases and in all five folds, and the gain persisted with final-epoch checkpoints (+1.47 points, folds 1--4) and against SwinUNETR trained with the same deep supervision (+0.60 points). The uncertainty map detected misclassified voxels with an area under the receiver operating characteristic curve of 0.862, lower than softmax entropy (0.894), and mainly highlighted organ boundaries. Kalman-filter decoder fusion is a promising modification of SwinUNETR for abdominal CT segmentation; other architectures and datasets remain to be tested.}


\maketitle

\section{Introduction}

Automatic segmentation of abdominal organs on computed tomography (CT) is used in radiotherapy planning, surgical planning, and quantitative imaging, where manual contouring is slow and varies between observers \cite{Cardenas2019}. Convolutional encoder--decoder networks derived from U-Net \cite{Ronneberger2015,Cicek2016,Milletari2016} are the standard approach to this problem \cite{Gibson2018,Wasserthal2023}, and the self-configuring nnU-Net framework has become a strong baseline \cite{Isensee2021}. Vision transformers have since been added to the encoder to capture long-range context. UNETR uses a plain transformer \cite{Hatamizadeh2022a}, SwinUNETR \cite{Hatamizadeh2022b,Tang2022} uses the hierarchical Swin transformer with shifted windows \cite{Liu2021}, and related designs include TransUNet, nnFormer and UNETR++ \cite{Chen2024,Zhou2023,Shaker2024}. However, careful benchmark studies show that these transformer models do not consistently outperform well-configured convolutional networks \cite{Isensee2024}. This motivates a closer look at other parts of these architectures, such as the decoder. In almost all of these networks, the decoder recovers resolution in the same way: the upsampled coarse features are concatenated with the encoder's skip features at the same scale and mixed by convolutions. The convolution weights are the same at every voxel, and the network does not explicitly estimate how reliable each source is, although this reliability varies across the image. Near organ boundaries the skip features carry detail that the coarse prediction lacks, whereas in low-contrast or noisy regions they can be unreliable. Redesigned skip connections, such as the nested dense skip connections of UNet++ \cite{Zhou2020} and attention gates \cite{Schlemper2019}, address part of this problem, but neither weights the two sources by an explicit estimate of their uncertainty.

For a state that changes over time, the Kalman filter combines a predicted state with a noisy measurement through a gain that depends on their estimated variances \cite{Kalman1960}. Kalman filters with learned components have been built into neural networks for tracking and state estimation, where the network provides the quantities that the classical filter needs \cite{Haarnoja2016,Krishnan2015,Becker2019,Revach2022}. Kalman-type fusion has appeared in segmentation networks only recently, for example to fuse multi-scale lesion features in a two-dimensional plant-disease segmentation network \cite{Yan2025} and to combine the successive estimates of a diffusion model for prostate ultrasound \cite{Kuang2026}. To our knowledge, it has not been used to fuse skip connections across the scales of a volumetric decoder. A decoder that propagates variances also provides an uncertainty estimate. Uncertainty maps can guide a clinician's review to uncertain regions, but common estimators need several forward passes, as in Monte Carlo dropout and deep ensembles \cite{Gal2016,Lakshminarayanan2017}, or a separate output trained with a heteroscedastic likelihood loss \cite{Nix1994,Kendall2017}. Propagating variances through a network in a single pass has been explored for classification and regression \cite{Gast2018}. In medical image segmentation, the reliability of uncertainty estimates has been studied in detail \cite{Jungo2019,Mehrtash2020}, and the softmax probability of the predicted class remains a simple and strong baseline \cite{Hendrycks2017}. In this work, we treat the decoder as a coarse-to-fine Kalman filter. We propose Swin-TransKalman (Swin-TK), which keeps the Swin transformer encoder of SwinUNETR and replaces each concatenation decoder block with a Kalman fusion block (Fig.~1). Each block treats the skip features as a measurement and fuses them with the state predicted from the coarser scale through a learned Kalman gain for each voxel and channel. The variance propagated to full resolution is converted into an uncertainty map. The main contributions of this work are as follows:
\begin{enumerate}
\item We propose Kalman fusion blocks that replace the concatenation blocks of the SwinUNETR decoder. They combine decoder and skip features with voxel- and channel-wise gains computed from propagated variances and learned measurement noise, with only 1\% more parameters and similar FLOPs.
\item In five-fold cross-validation on the FLARE22 abdominal CT dataset \cite{Ma2024}, with the same training settings and paired statistical tests, we show that Swin-TK achieves a higher Dice similarity coefficient (DSC) and normalized surface Dice (NSD) than SwinUNETR. The DSC improvement persists with final-epoch checkpoints and against SwinUNETR trained with the same deep supervision.
\item We compare the single-pass uncertainty map derived from the propagated variance with softmax-based scores for detecting segmentation errors.
\end{enumerate}

\section{Methods}

\subsection{Dataset and cross-validation}

We used the 50 labelled abdominal CT scans released as the training set of the FLARE22 challenge \cite{Ma2024}. Each scan has voxel-wise reference annotations of 13 organs: liver, right kidney, spleen, pancreas, aorta, inferior vena cava (IVC), right and left adrenal glands, gallbladder, esophagus, stomach, duodenum and left kidney. The unlabelled scans of the challenge were not used. The 50 scans were split once into five folds of ten cases with a fixed random seed. Each configuration was trained five times, each time on 40 cases, and evaluated on the remaining ten, and therefore each case was evaluated exactly once by a model that had not seen it during training.

\subsection{Network architecture}

Swin-TK (Fig.~1a) uses the same encoder as the MONAI implementation of SwinUNETR \cite{Cardoso2022,Hatamizadeh2022b}, with a feature size of 48. A patch-embedding layer and four Swin transformer stages produce features at 1/2 to 1/32 of the input resolution. Residual convolution blocks turn the input and the features at 1/2 to 1/8 resolution into skip features $\mathbf{e}_0$ to $\mathbf{e}_3$ (48, 48, 96, and 192 channels) and the 1/32 features into a bottleneck $\mathbf{b}$ (768 channels). As in SwinUNETR, the 1/16 features are used directly as $\mathbf{e}_4$ (384 channels). Skip feature $\mathbf{e}_l$ has resolution $2^{-l}$ ($l = 0, \dots, 4$). SwinUNETR decodes these with five blocks that upsample the coarser features with a transposed convolution, concatenate them with the skip features and apply a residual convolution block. Swin-TK replaces each of these five blocks with a Kalman fusion block and leaves everything else unchanged.

\begin{figure}[!htbp]
\centering
\includegraphics[width=\textwidth]{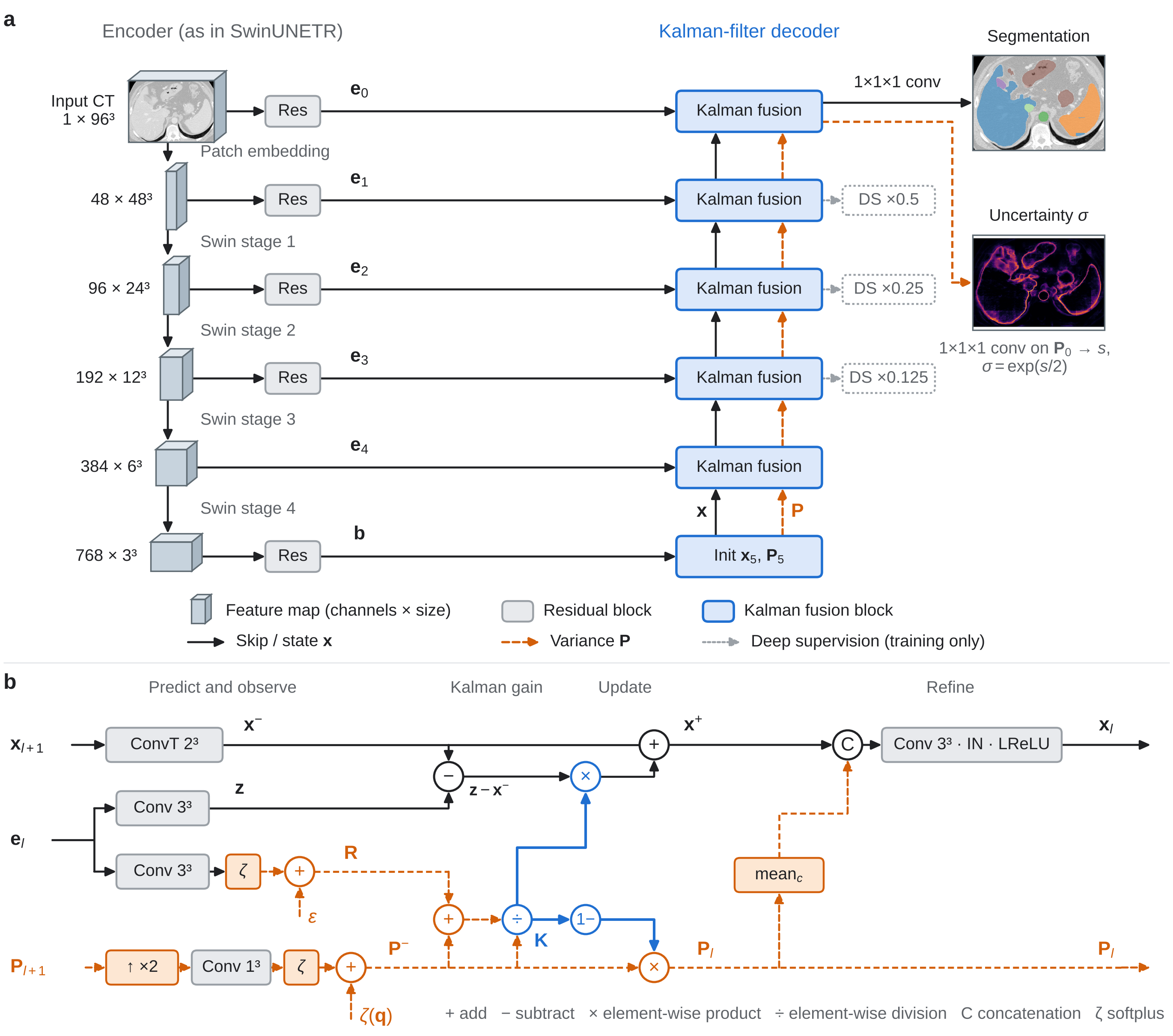}
\caption{Swin-TK. \textbf{a} Network overview for a $96^3$-voxel input patch; feature maps are labelled with their number of channels $\times$ spatial size. The Swin transformer encoder and the residual skip blocks (Res) of SwinUNETR are kept, and the five concatenation decoder blocks are replaced by Kalman fusion blocks that carry a feature state $\mathbf{x}$ (solid) and a per-voxel, per-channel variance $\mathbf{P}$ (dashed) from 1/32 to full resolution. The segmentation logits are computed from the final state and the uncertainty map $\sigma$ from the final variance; the deep-supervision (DS) heads are used only in training. The thumbnails show an axial slice of case 0039 and the corresponding outputs of Swin-TK. \textbf{b} Operations of one Kalman fusion block (Eqs. 1--4). $\zeta$, softplus; ConvT, transposed convolution; $\uparrow$$\times$2, trilinear upsampling; mean$_c$, mean over channels; IN, instance normalization; LReLU, leaky rectified linear unit.}\label{fig1}
\end{figure}

Each Kalman fusion block (Fig.~1b) maintains a feature state $\mathbf{x}_l$ and a variance $\mathbf{P}_l$ of the same size, that is, one variance per voxel and channel (a diagonal covariance). Starting from $\mathbf{x}_5 = \mathbf{b}$ and $\mathbf{P}_5 = \zeta(\mathbf{W}_0 \ast \mathbf{b})$, where $\ast$ denotes convolution and $\zeta$ the softplus function, block $l$ computes
\begin{equation}
\mathbf{x}^{-} = \mathrm{ConvT}(\mathbf{x}_{l+1}), \qquad \mathbf{P}^{-} = \zeta\left(\mathbf{W}_P \ast {\uparrow}\mathbf{P}_{l+1}\right) + \zeta(\mathbf{q})
\end{equation}
\begin{equation}
\mathbf{z} = \mathbf{W}_z \ast \mathbf{e}_l, \qquad \mathbf{R} = \zeta\left(\mathbf{W}_R \ast \mathbf{e}_l\right) + \epsilon
\end{equation}
\begin{equation}
\mathbf{K} = \frac{\mathbf{P}^{-}}{\mathbf{P}^{-} + \mathbf{R}}, \qquad \mathbf{x}^{\text{+}} = \mathbf{x}^{-} + \mathbf{K} \odot \left(\mathbf{z} - \mathbf{x}^{-}\right), \qquad \mathbf{P}_l = (1 - \mathbf{K}) \odot \mathbf{P}^{-}
\end{equation}
\begin{equation}
\mathbf{x}_l = \phi\left(\lbrack \mathbf{x}^{\text{+}}, \overline{\mathbf{P}}_l \rbrack\right)
\end{equation}
Here ConvT is a $2 \times 2 \times 2$ transposed convolution with stride 2, ${\uparrow}$ is trilinear upsampling, $\mathbf{W}_0$ and $\mathbf{W}_P$ are $1 \times 1 \times 1$ convolutions, $\mathbf{W}_z$ and $\mathbf{W}_R$ are $3 \times 3 \times 3$ convolutions, $\mathbf{q}$ is a learned vector of process-noise parameters (one per channel), and $\epsilon = 10^{-4}$. The division in Eq.~(3) and $\odot$ are element-wise, $\overline{\mathbf{P}}_l$ is the mean of $\mathbf{P}_l$ over channels, $\lbrack \cdot,\cdot \rbrack$ denotes channel concatenation, and $\phi$ is a $3 \times 3 \times 3$ convolution followed by instance normalization and a leaky rectified linear unit. Each element of the gain lies between 0 and 1. Where the predicted variance is small relative to the measurement noise, the gain is close to 0 and the block keeps the upsampled prediction. Where the measurement noise is small relative to the predicted variance, the gain is close to 1 and the state moves towards the skip features. The update always reduces the variance, whereas the learned transition and the process noise can increase it from one scale to the next. Because the covariance is diagonal, no matrix inversion is needed. Under mixed-precision training, Eqs.~(1)--(3) are evaluated in 32-bit floating point.

The final state $\mathbf{x}_0$ is mapped to logits for 14 classes (13 organs and background) by the $1 \times 1 \times 1$ output convolution of SwinUNETR. Another $1 \times 1 \times 1$ convolution maps the final variance $\mathbf{P}_0$ to a per-voxel log-variance $s$, and the uncertainty map is $\sigma = \exp(s/2)$. For deep supervision, $1 \times 1 \times 1$ convolutions produce auxiliary logits from the states at 1/2, 1/4 and 1/8 resolution; they are used only during training. At inference, Swin-TK has 62.80 M parameters, 1.0\% more than SwinUNETR (62.19 M), and needs 635.8 GFLOPs per $96^3$-voxel input window, compared with 637.0 GFLOPs for SwinUNETR.

\subsection{Training objective}

Swin-TK was trained with the loss
\begin{equation}
\mathcal{L} = \mathcal{L}_{\mathrm{DCE}}(\hat{y}, y) + \sum_{k=1}^{3} w_k\, \mathcal{L}_{\mathrm{DCE}}(\hat{y}_k, y_k) + \lambda(t)\, \mathcal{L}_{\sigma},
\end{equation}
where $\mathcal{L}_{\mathrm{DCE}}$ is the sum of the soft Dice and cross-entropy losses, $\hat{y}_k$ are the auxiliary outputs at 1/2, 1/4 and 1/8 resolution with weights $w_k$ = 0.5, 0.25 and 0.125, and $y_k$ are the reference labels downsampled by nearest-neighbour interpolation \cite{Lee2015,Dou2017}. The uncertainty term is
\begin{equation}
\mathcal{L}_{\sigma} = \frac{1}{N} \sum_{v=1}^{N} \left( \exp(-s_v)\, c_v + \frac{s_v}{2} \right),
\end{equation}
where $N$ is the number of voxels in a patch, $c_v$ is the voxel-wise cross-entropy of the main output, treated as a constant, and $s_v$ is clamped to $\lbrack -3, 3 \rbrack$. This heteroscedastic likelihood loss lets the predicted uncertainty vary across voxels \cite{Nix1994,Kendall2017}. For fixed $c_v > 0$ and without clamping, the loss is minimized at $\exp(s_v) = 2c_v$, and therefore $\sigma$ is trained to follow the voxel-wise cross-entropy. The gradient of this term flows back through the variance path of every Kalman block. The weight $\lambda(t) = 0.1 \min(1, t/100)$, where $t$ is the epoch, increases linearly over the first 100 epochs. SwinUNETR was trained with $\mathcal{L}_{\mathrm{DCE}}$ alone, as in its reference implementation; the effect of deep supervision is examined in the ablation study.

\subsection{Implementation and training}

Both networks were implemented in PyTorch 2.6.0 with MONAI 1.5.2 \cite{Cardoso2022} and trained with the same procedure, adapted from nnU-Net \cite{Isensee2021}. Images were reoriented to a common RAS orientation and resampled to the median voxel spacing of the training cases of each fold (linear interpolation for images, nearest-neighbour for labels). Intensities were clipped to the 0.5th and 99.5th percentiles of the foreground intensities of the training cases and normalized with the mean and standard deviation of these foreground intensities. The images were then cropped to the foreground and padded to at least $96^3$ voxels. Training patches of $96^3$ voxels were centred on foreground or background voxels with equal probability. They were augmented by random flips along each axis and 90$^\circ$ rotations (probability 0.5 each) and by intensity scaling, intensity shifting, Gaussian noise, Gaussian smoothing, and gamma adjustment (probability 0.15 each). We used stochastic gradient descent with Nesterov momentum 0.99, weight decay $3 \times 10^{-5}$, an initial learning rate of 0.01 with polynomial decay (exponent 0.9), batches of two patches, 1000 epochs of 250 iterations, bfloat16 mixed precision and gradient-norm clipping at 12. Every 25 epochs, the model was evaluated on the held-out fold by sliding-window inference ($96^3$ windows, 50\% overlap, uniform blending), and the checkpoint with the highest mean validation DSC was kept. The final-epoch checkpoint was also kept for all folds of Swin-TK and for folds 1--4 of SwinUNETR. All runs used the same data split and random seed on a single NVIDIA GeForce RTX 3090 GPU (24 GB).

\subsection{Evaluation}

Each of the 50 cases was segmented once, by the model that had not been trained on it, using the sliding-window inference described above without post-processing. Segmentation accuracy was measured on the resampled volumes by the Dice similarity coefficient (DSC) of each organ and summarized per case as the mean over the 13 organs \cite{MaierHein2024}. Boundary accuracy was measured by the normalized surface Dice (NSD) \cite{Nikolov2021} with the organ-specific tolerances of the FLARE22 evaluation \cite{Ma2024}. The tolerance was 2 mm for the aorta, IVC, adrenal glands and gallbladder; 3 mm for the kidneys, spleen and esophagus; 5 mm for the liver, pancreas and stomach; and 7 mm for the duodenum. To check whether selecting the best validation checkpoint helped one model more than the other, we repeated the comparison with the final-epoch checkpoints of folds 1--4 (40 cases), the folds for which both models had these checkpoints. To assess the uncertainty map, we measured how well each voxel-wise score separated misclassified from correctly classified voxels within the union of the predicted and reference foreground (at most 300,000 randomly sampled voxels per case). For each case, we computed the area under the receiver operating characteristic curve (AUROC) and the average precision (AP; the area under the precision--recall curve, whose chance level equals the error rate), and we averaged both over cases. Besides $\sigma$, we evaluated three softmax-based scores for each network: one minus the maximum softmax probability \cite{Hendrycks2017}, the entropy of the softmax distribution and the negative margin between the two largest probabilities. The image gradient magnitude served as a negative control.

\subsection{Statistical analysis}

Models were compared on paired per-case values. We report the mean difference with a 95\% percentile bootstrap confidence interval (CI; 20,000 resamples) \cite{Efron1979} and the number of cases in which Swin-TK was better. Two-sided p-values were obtained from the Wilcoxon signed-rank test \cite{Wilcoxon1945}, the paired t-test and a sign-flip permutation test (50,000 permutations, with signs flipped per case). Per-organ differences were tested with the Wilcoxon signed-rank test, and the p-values were adjusted for the 13 organs with Holm's procedure \cite{Holm1979}. Differences in DSC and NSD are given in percentage points (pp), and a p-value below 0.05 was considered significant.

\subsection{Ablation study}

To examine where the improvement comes from, we trained two variants with the same settings and data split. The first was SwinUNETR with the same three deep-supervision heads as Swin-TK, to test whether the improvement remained when both models used deep supervision. The second was Swin-TK with Kalman-style gating also added inside the Swin encoder: each token carries a confidence value that is passed through the transformer blocks, gates their residual connections and biases the attention weights.

\subsection{Use of large language models}

Claude (Anthropic) was used to help write and debug the training, evaluation and plotting code and to draft and edit the manuscript. The authors reviewed and verified all code, results, and text and take full responsibility for the content of this article.

\section{Results}

\subsection{Segmentation accuracy}

Swin-TK achieved a mean DSC of 0.8750, compared with 0.8649 for SwinUNETR (Table 1), a paired difference of +1.01 pp (95\% CI 0.53 to 1.58 pp). The difference was significant under all three tests (Wilcoxon p = 0.0002, paired t-test p = 0.0007, permutation p = 0.0001). Swin-TK achieved a higher DSC in 35 of the 50 cases (Fig.~2) and in each of the five folds, by 0.27 to 1.42 pp. The largest gain for a single case was in case 0026, which had the lowest SwinUNETR DSC (from 0.579 to 0.685). Boundary accuracy improved as well: the mean NSD rose from 0.8917 to 0.9043 (+1.26 pp; 95\% CI 0.63 to 1.98 pp; higher for Swin-TK in 33 of 50 cases; Wilcoxon p = 0.0004, paired t-test p = 0.0007, permutation p $<$~0.0001). NSD increased for 11 of the 13 organs, most for the gallbladder (+2.73 pp) and stomach (+2.18 pp), and decreased slightly for the right kidney ($-$0.66 pp) and right adrenal gland ($-$0.53 pp). The improvement persisted with final-epoch checkpoints. On the 40 cases of folds 1--4, the final-epoch checkpoints gave a mean DSC of 0.8783 for Swin-TK and 0.8636 for SwinUNETR, a difference of +1.47 pp (95\% CI 0.79 to 2.26 pp; Swin-TK better in 31 of 40 cases; Wilcoxon p = 0.0001, paired t-test p = 0.0004, permutation p $<$~0.0001), compared with +0.97 pp for the selected checkpoints on the same cases. Selecting the best validation checkpoint raised the DSC of SwinUNETR by 0.77 pp (95\% CI 0.22 to 1.41 pp; paired t-test p = 0.017, Wilcoxon p = 0.31) and that of Swin-TK by only 0.26 pp.

\begin{table}[!htbp]
\caption{Segmentation accuracy of SwinUNETR and Swin-TK in five-fold cross-validation on FLARE22. Differences are Swin-TK minus SwinUNETR in percentage points (pp); fold values are means over the ten cases of each fold}\label{tab1}
\footnotesize
\begin{tabularx}{\textwidth}{@{}>{\raggedright\arraybackslash\hsize=1.600\hsize}X>{\centering\arraybackslash\hsize=0.880\hsize}X>{\centering\arraybackslash\hsize=0.880\hsize}X>{\centering\arraybackslash\hsize=0.880\hsize}X>{\centering\arraybackslash\hsize=0.880\hsize}X>{\centering\arraybackslash\hsize=0.880\hsize}X@{}}
\toprule
Metric & SwinUNETR & Swin-TK & Difference, pp (95\% CI) & Swin-TK better & p (Wilcoxon / t / permutation) \\
\midrule
DSC, all cases (n = 50) & 0.8649 & 0.8750 & +1.01 (0.53, 1.58) & 35/50 & 0.0002 / 0.0007 / 0.0001 \\
DSC, fold 0 & 0.8395 & 0.8510 & +1.15 &  &  \\
DSC, fold 1 & 0.8706 & 0.8848 & +1.42 &  &  \\
DSC, fold 2 & 0.8740 & 0.8875 & +1.35 &  &  \\
DSC, fold 3 & 0.8704 & 0.8788 & +0.84 &  &  \\
DSC, fold 4 & 0.8700 & 0.8727 & +0.27 &  &  \\
NSD, all cases (n = 50) & 0.8917 & 0.9043 & +1.26 (0.63, 1.98) & 33/50 & 0.0004 / 0.0007 / $<$~0.0001 \\
DSC, final epoch, folds 1--4 (n = 40) & 0.8636 & 0.8783 & +1.47 (0.79, 2.26) & 31/40 & 0.0001 / 0.0004 / $<$~0.0001 \\
\botrule
\end{tabularx}
\end{table}

\begin{figure}[!htbp]
\centering
\includegraphics[width=0.55\textwidth]{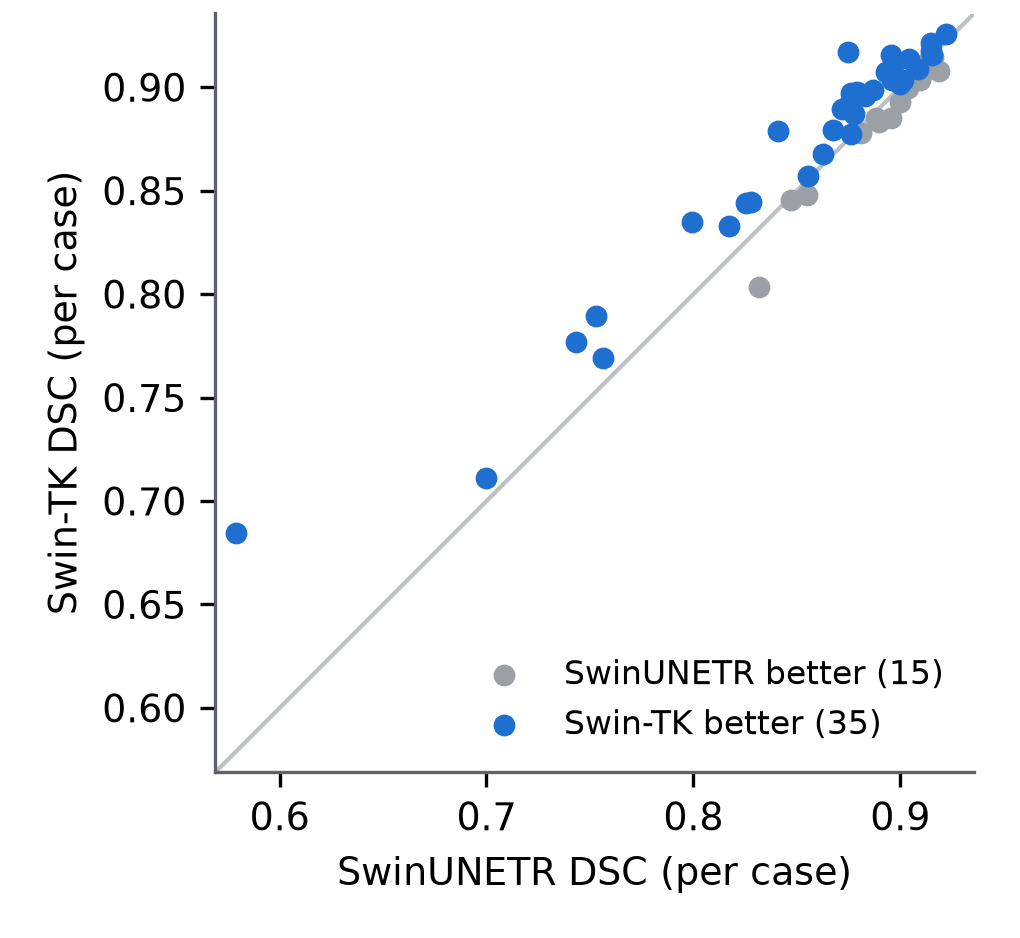}
\caption{Per-case DSC (mean over 13 organs) of Swin-TK plotted against that of SwinUNETR for the 50 cross-validation cases. Points above the diagonal are cases in which Swin-TK was better (35 of 50)}\label{fig2}
\end{figure}

\subsection{Per-organ accuracy}

Mean DSC increased for 11 of the 13 organs (Table 2, Fig.~3), by 0.81 pp (aorta) to 1.94 pp (duodenum). It decreased slightly for the right kidney ($-$0.78 pp) and the right adrenal gland ($-$0.49 pp), but neither decrease was significant. Eight organs had an uncorrected p-value below 0.05. After Holm adjustment for the 13 organs, the improvements for the IVC (+1.33 pp, adjusted p $<$~0.001), the liver (+1.00 pp, adjusted p $<$~0.002), and the stomach (+1.60 pp, adjusted p = 0.035) remained significant. Those for the duodenum and the aorta were not significant after adjustment (adjusted p = 0.059 and 0.060). The mean gain for the left kidney (+1.19 pp) was not significant in the signed-rank test (p = 0.99).

\begin{table}[!htbp]
\caption{Per-organ mean DSC over the 50 cross-validation cases. $\Delta$, Swin-TK minus SwinUNETR in percentage points; p, two-sided Wilcoxon signed-rank test; adjusted p, Holm adjustment for 13 organs}\label{tab2}
\footnotesize
\begin{tabularx}{\textwidth}{@{}>{\raggedright\arraybackslash\hsize=1.400\hsize}X>{\centering\arraybackslash\hsize=0.920\hsize}X>{\centering\arraybackslash\hsize=0.920\hsize}X>{\centering\arraybackslash\hsize=0.920\hsize}X>{\centering\arraybackslash\hsize=0.920\hsize}X>{\centering\arraybackslash\hsize=0.920\hsize}X@{}}
\toprule
Organ & SwinUNETR & Swin-TK & $\Delta$ (pp) & p & Adjusted p \\
\midrule
Liver & 0.9669 & 0.9769 & +1.00 & 0.0001 & $<$~0.002 \\
Right kidney & 0.9345 & 0.9267 & $-$0.78 & 0.8934 & 1.0000 \\
Spleen & 0.9370 & 0.9513 & +1.43 & 0.0345 & 0.2070 \\
Pancreas & 0.7641 & 0.7743 & +1.02 & 0.2451 & 0.9385 \\
Aorta & 0.9437 & 0.9518 & +0.81 & 0.0067 & 0.0603 \\
IVC & 0.8932 & 0.9066 & +1.33 & $<$~0.0001 & $<$~0.001 \\
Right adrenal gland & 0.8180 & 0.8131 & $-$0.49 & 0.1877 & 0.9385 \\
Left adrenal gland & 0.7902 & 0.8073 & +1.70 & 0.2260 & 0.9385 \\
Gallbladder & 0.8290 & 0.8421 & +1.31 & 0.0115 & 0.0920 \\
Esophagus & 0.8185 & 0.8287 & +1.02 & 0.0262 & 0.1834 \\
Stomach & 0.8929 & 0.9089 & +1.60 & 0.0032 & 0.0352 \\
Duodenum & 0.7339 & 0.7533 & +1.94 & 0.0059 & 0.0590 \\
Left kidney & 0.9221 & 0.9340 & +1.19 & 0.9924 & 1.0000 \\
Mean of 13 organs & 0.8649 & 0.8750 & +1.01 &  &  \\
\botrule
\end{tabularx}
\end{table}

\begin{figure}[!htbp]
\centering
\includegraphics[width=0.55\textwidth]{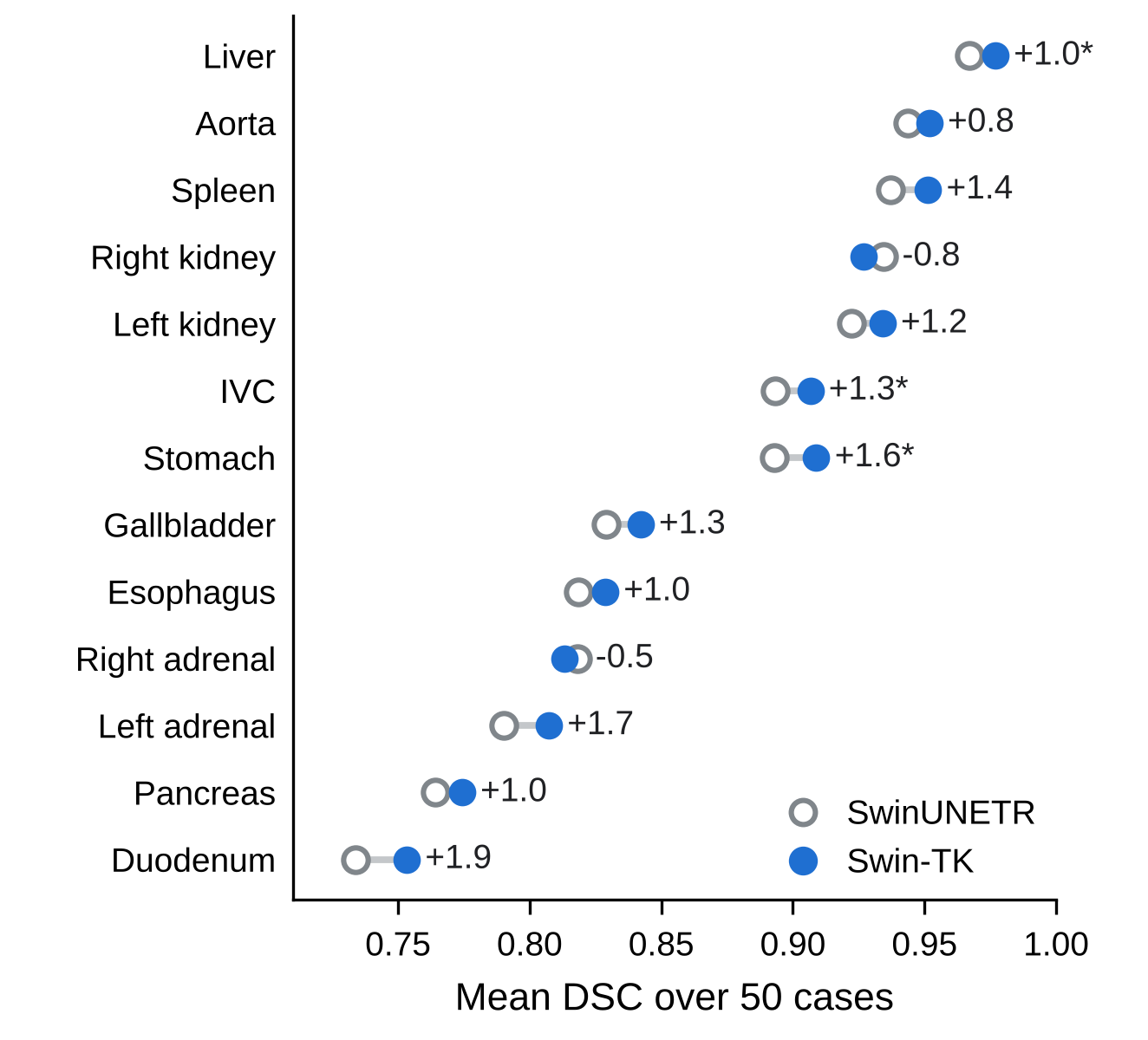}
\caption{Per-organ mean DSC over the 50 cases. Open circles, SwinUNETR; filled circles, Swin-TK. Numbers give the change in percentage points; * Holm-adjusted Wilcoxon p $<$~0.05. Organs are ordered by the DSC of SwinUNETR, with the most difficult at the bottom}\label{fig3}
\end{figure}

\subsection{Qualitative comparison}

Fig.~4 shows four cases, each at the axial slice with the largest net change in errors between the two models. The cases were taken from a candidate set chosen by a fixed rule: the four largest gains, the two gains closest to the median and the largest loss. In case 0039 (+4.20 pp), SwinUNETR labelled a rectangular part of the spleen as liver, with straight edges that follow the sliding-window tiles, whereas Swin-TK labelled the spleen correctly. In case 0041 (+3.67 pp), SwinUNETR produced fragmented predictions and missed regions in the liver and the right kidney, which Swin-TK recovered. In case 0029, a typical case (+0.65 pp), the differences were limited to organ boundaries and to small isolated false-positive regions, most of which Swin-TK did not produce. In case 0047 ($-$2.81 pp), the largest loss, Swin-TK labelled the posterior part of the right kidney as left kidney and a small nearby region as spleen, again in a block with straight, tile-aligned edges.

\begin{figure}[!htbp]
\centering
\includegraphics[width=\textwidth]{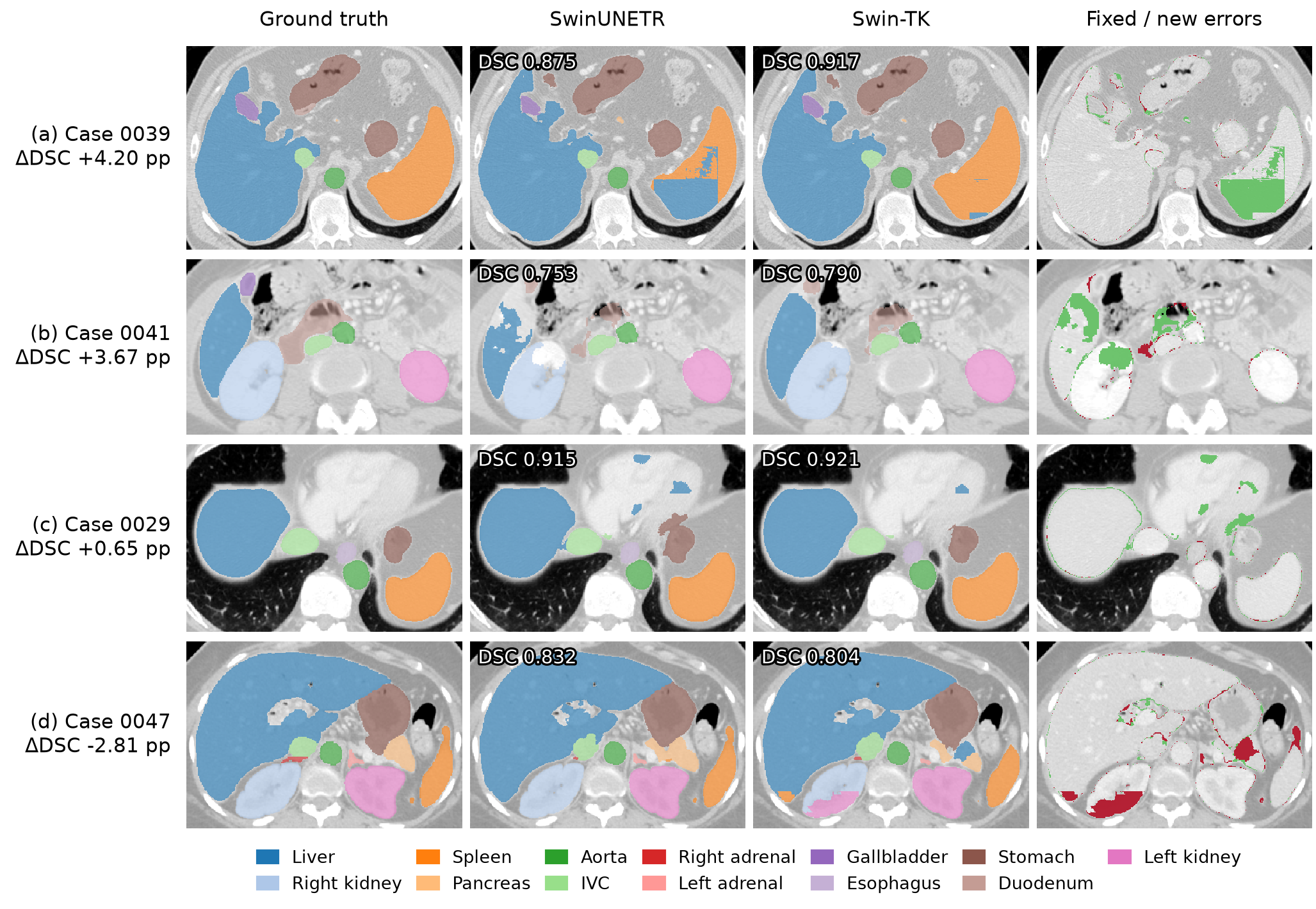}
\caption{Axial slices from cases with large gains (\textbf{a}, \textbf{b}), a typical gain (\textbf{c}) and the largest loss (\textbf{d}) of Swin-TK relative to SwinUNETR. Columns: reference segmentation, SwinUNETR, Swin-TK, and the voxels misclassified by SwinUNETR but correct with Swin-TK (fixed errors, light green) or misclassified only by Swin-TK (new errors, dark red). The case DSC is printed in each prediction panel. For each case, the slice with the largest net change in errors was shown, and therefore the slices emphasize the differences between the models. Images are in radiological orientation (patient's right on the left of the image)}\label{fig4}
\end{figure}

\subsection{Uncertainty map}

Table 3 shows how well each score identified misclassified voxels. The $\sigma$ map of Swin-TK separated errors from correctly classified voxels well above chance (AUROC 0.8620; AP 0.3554, four times the error rate of 8.9\%). Its AUROC was higher than that of the image-gradient control (0.7013), but its AUROC and AP were lower than those of the softmax-based scores of the same network (entropy: AUROC 0.8938, AP 0.4822). The difference between $\sigma$ and entropy was $-$0.0318 in AUROC (95\% CI $-$0.0430 to $-$0.0215; $\sigma$ higher in 4 of 50 cases; Wilcoxon p $<$~0.0001) and $-$0.1268 in AP ($\sigma$ higher in none of the cases). The softmax-based scores of Swin-TK had a higher mean AUROC but a lower mean AP than those of SwinUNETR (one minus the maximum softmax probability: AUROC 0.8938 versus 0.8817, AP 0.4861 versus 0.4915). These comparisons are indirect, because the two models make different errors and have different error rates.

\begin{table}[!htbp]
\caption{Detection of misclassified voxels by voxel-wise uncertainty scores (mean $\pm$ standard deviation over 50 cases; evaluated within the union of the predicted and reference foreground). The chance level of AP equals the error rate}\label{tab3}
\footnotesize
\begin{tabularx}{\textwidth}{@{}>{\raggedright\arraybackslash\hsize=1.800\hsize}X>{\centering\arraybackslash\hsize=0.800\hsize}X>{\centering\arraybackslash\hsize=0.800\hsize}X>{\centering\arraybackslash\hsize=0.800\hsize}X>{\centering\arraybackslash\hsize=0.800\hsize}X@{}}
\toprule
Score & SwinUNETR AUROC & SwinUNETR AP & Swin-TK AUROC & Swin-TK AP \\
\midrule
$\sigma$ (variance-derived) & -- & -- & 0.8620 $\pm$ 0.082 & 0.3554 $\pm$ 0.042 \\
1 $-$ maximum softmax probability & 0.8817 $\pm$ 0.095 & 0.4915 $\pm$ 0.058 & 0.8938 $\pm$ 0.079 & 0.4861 $\pm$ 0.043 \\
Softmax entropy & 0.8819 $\pm$ 0.095 & 0.4870 $\pm$ 0.059 & 0.8938 $\pm$ 0.078 & 0.4822 $\pm$ 0.046 \\
Negative softmax margin & 0.8813 $\pm$ 0.095 & 0.4899 $\pm$ 0.057 & 0.8936 $\pm$ 0.079 & 0.4849 $\pm$ 0.043 \\
Image gradient magnitude (control) & 0.6886 $\pm$ 0.068 & 0.1947 $\pm$ 0.090 & 0.7013 $\pm$ 0.057 & 0.1805 $\pm$ 0.072 \\
Error rate (chance level of AP) &  & 10.3\% &  & 8.9\% \\
\botrule
\end{tabularx}
\end{table}

Fig.~5 illustrates how the scores differ. The $\sigma$ map was high along organ boundaries, where most errors form thin bands, and low inside organs. In case 0047, the part of the right kidney labelled as left kidney appeared as a bright block in the map of one minus the maximum softmax probability but was barely visible in the $\sigma$ map. In case 0026, most of the stomach was misclassified by Swin-TK, and only the softmax-based score was high over parts of this region.

\begin{figure}[!htbp]
\centering
\includegraphics[width=\textwidth]{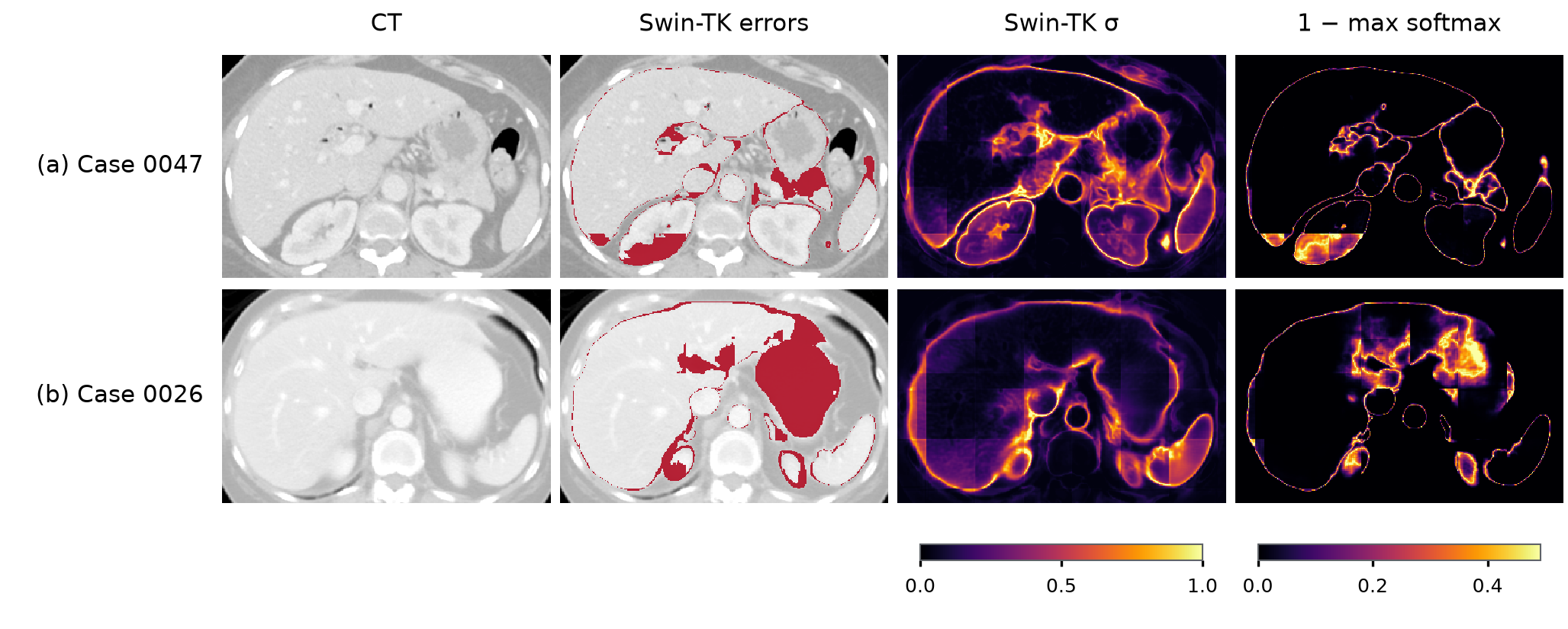}
\caption{Uncertainty maps of Swin-TK for (\textbf{a}) case 0047, the largest DSC loss, and (\textbf{b}) case 0026, the largest DSC gain and the lowest DSC of Swin-TK. Columns: CT, voxels misclassified by Swin-TK (dark red), $\sigma$, and one minus the maximum softmax probability. Each map column uses one colour scale for both cases}\label{fig5}
\end{figure}

\subsection{Ablation study}

Deep supervision alone raised the mean DSC of SwinUNETR from 0.8649 to 0.8690 (Table 4). Swin-TK remained better than SwinUNETR with the same deep-supervision heads, by 0.60 pp (95\% CI 0.15 to 1.02 pp; SwinUNETR with deep supervision was better in 15 of 50 cases; Wilcoxon p = 0.0006, paired t-test p = 0.012), and therefore the improvement is not explained by deep supervision alone. Adding Kalman-style gating inside the encoder gave no significant further improvement: this variant reached a mean DSC of 0.8755, +0.05 pp relative to Swin-TK (95\% CI $-$0.43 to 0.54 pp; Wilcoxon p = 0.72).

\begin{table}[!htbp]
\caption{Ablation study (five-fold cross-validation, 50 cases). DS, deep supervision; $\mathcal{L}_\sigma$, uncertainty term; $\Delta$, difference from Swin-TK in percentage points with 95\% bootstrap CI; p, Wilcoxon signed-rank test}\label{tab4}
\footnotesize
\begin{tabularx}{\textwidth}{@{}>{\raggedright\arraybackslash\hsize=1.900\hsize}X>{\centering\arraybackslash\hsize=0.500\hsize}X>{\centering\arraybackslash\hsize=0.500\hsize}X>{\centering\arraybackslash\hsize=1.400\hsize}X>{\centering\arraybackslash\hsize=0.800\hsize}X>{\centering\arraybackslash\hsize=1.300\hsize}X>{\centering\arraybackslash\hsize=0.600\hsize}X@{}}
\toprule
Variant & DS & $\mathcal{L}_\sigma$ & Decoder fusion & Mean DSC & $\Delta$ (pp, 95\% CI) & p \\
\midrule
SwinUNETR & -- & -- & concatenation & 0.8649 & $-$1.01 ($-$1.58, $-$0.53) & 0.0002 \\
SwinUNETR + DS & \checkmark & -- & concatenation & 0.8690 & $-$0.60 ($-$1.02, $-$0.15) & 0.0006 \\
\textbf{Swin-TK (proposed)} & \checkmark & \checkmark & Kalman gain & \textbf{0.8750} & reference &  \\
Swin-TK + encoder gating & \checkmark & \checkmark & Kalman gain & 0.8755 & +0.05 ($-$0.43, 0.54) & 0.72 \\
\botrule
\end{tabularx}
\end{table}

\section{Discussion}

Replacing the concatenation blocks of the SwinUNETR decoder with Kalman fusion blocks increased the mean DSC by 1.01 pp, with 1\% more parameters and similar FLOPs. The mean DSC was higher in all five folds, in 35 of 50 cases and for 11 of 13 organs, and the mean NSD was also higher. The DSC improvement persisted with final-epoch checkpoints in folds 1--4 and remained significant against SwinUNETR trained with the same deep supervision. Apart from the decoder blocks, Swin-TK differed from SwinUNETR only in its deep supervision and uncertainty loss; the encoder, preprocessing, optimization settings, and inference procedure were the same. For each voxel and channel, the fusion block computes a gain that sets how far the state moves from the upsampled prediction towards the skip features. The gain is computed from two learned quantities: the variance carried over from the coarser scale and the noise level estimated from the skip features. Concatenation followed by convolution also learns how to combine the two sources, but with the same weights at every voxel and without an explicit uncertainty estimate. Attention gates compute spatial weights from the skip features and a gating signal from a coarser scale \cite{Schlemper2019}, but they do not propagate an uncertainty estimate across scales. Adding Kalman-style gating to the encoder brought no further improvement. Our ablations, however, do not separate the contributions of the Kalman gain and the uncertainty loss. We also did not test whether the improvement requires the Kalman form of the gain, in which the gain depends on the propagated variance, or whether a plain learned gate would give the same result. We do not claim that the learned variances behave like calibrated Kalman variances; the block may work mainly as a stable gate whose gain always lies between 0 and 1.

Both models produced block-shaped labelling errors with straight edges that follow the sliding-window tiles: SwinUNETR in case 0039 and Swin-TK in case 0047. These errors may result from the limited context of a $96^3$ window, which can be too small to tell left from right or an organ from a similar-looking neighbour, and uniform blending of overlapping windows did not remove them. Larger windows, Gaussian-weighted blending, test-time augmentation, or connected-component post-processing could reduce such errors for both models. We kept inference identical and without post-processing so that the two models were compared under the same conditions. The variance path provides an uncertainty map in the same forward pass, unlike Monte Carlo dropout or ensembles \cite{Gal2016,Lakshminarayanan2017}. As a detector of misclassified voxels, however, $\sigma$ scored lower than the softmax entropy of the same network. In the examples of Fig.~5, $\sigma$ was high mainly along organ boundaries and responded weakly to confusion between organs. A possible explanation is that $\sigma$ is trained to predict the voxel-wise cross-entropy (Eq. 6). It may therefore learn where errors usually occur (at boundaries) rather than where the network confuses two organs, which the softmax distribution shows directly. Based on these results, $\sigma$ should not be used in place of softmax-based scores. Whether it adds information to them, for example for checking boundary quality, needs a dedicated study, and its calibration was not assessed \cite{Jungo2019,Mehrtash2020}.

\subsection{Limitations and future work}

This study has several limitations. Our absolute DSC values cannot be compared with the results of the FLARE22 challenge, which were obtained on separate validation and test sets by methods that could also use the unlabelled scans \cite{Ma2024}. Well-configured convolutional networks also outperform SwinUNETR on several benchmarks \cite{Isensee2024}. This study evaluated a decoder modification within SwinUNETR under the same training and inference settings rather than aiming for a new state of the art, and comparisons with other architectures are still needed. We used a single public dataset of 50 scans and no external test set, and DSC and NSD were computed on the resampled volumes rather than at the original voxel spacing. For each configuration, one model was trained per fold with a fixed random seed; repeated runs with different seeds were not performed. The comparison with SwinUNETR trained with deep supervision controls for that difference, but we did not isolate the contributions of the uncertainty term or of the Kalman form of the gain, for example by comparison with a plain learned gate. Finally, we did not measure runtime or memory beyond parameter counts and FLOPs.

Future work will address these limitations. Three further variants would help to show which parts of the block account for the improvement: Swin-TK with a plain learned gate of the same size in place of the Kalman gain, Swin-TK without deep supervision and Swin-TK without the uncertainty term. Because the Kalman fusion block uses only the decoder and skip features, it can also be inserted into convolutional U-shaped networks such as nnU-Net \cite{Isensee2021}. Testing it there, with several random seeds and on an external test set, would show whether the improvement holds beyond SwinUNETR and FLARE22.

\section{Conclusion}

Treating the SwinUNETR decoder as a coarse-to-fine Kalman filter increased the mean DSC and NSD of 13 abdominal organs in CT, with 1\% more parameters and similar FLOPs. The mean DSC was higher in all five folds, in 35 of 50 cases and for 11 of 13 organs, and the DSC improvement persisted with final-epoch checkpoints and against SwinUNETR trained with the same deep supervision. The propagated variance provides a single-pass uncertainty map that highlights organ boundaries but detects misclassified voxels less well than softmax entropy. Kalman fusion blocks are a promising replacement for the concatenation blocks of SwinUNETR, but further ablations and tests on other architectures and datasets are needed.

\backmatter

\bmhead{Acknowledgements}
This research work is partially supported by the National Science and Technology Council, Taiwan, under grant number 115-2221-E-032-001. We thank the organizers of the FLARE22 challenge for making the dataset publicly available.

\section*{Statements and Declarations}
\begin{itemize}
\item \textbf{Funding} This research was partially supported by the National Science and Technology Council, Taiwan, under grant number 115-2221-E-032-001.
\item \textbf{Competing interests} The authors have no relevant financial or non-financial interests to disclose.
\item \textbf{Author contributions} Conceptualization: Sheng-Wei Chan, Hsin-Jui Pan; Methodology: Sheng-Wei Chan, Chia-Min Lin; Formal analysis: Chun-Po Shen, Yung-Che Wang; Writing -- original draft: Sheng-Wei Chan; Writing -- review and editing: Jen-Shiun Chiang; Supervision: Jen-Shiun Chiang. All authors read and approved the final manuscript.
\item \textbf{Ethics approval} Not applicable. This study used only a publicly available, de-identified dataset (FLARE22).
\item \textbf{Consent to participate} Not applicable.
\item \textbf{Consent for publication} Not applicable.
\item \textbf{Data availability} The FLARE22 dataset is publicly available from the challenge organizers (\url{https://flare22.grand-challenge.org/}). The per-case results supporting the findings of this study are available from the corresponding author on reasonable request.
\item \textbf{Code availability} The source code of Swin-TK (the Kalman fusion block, the network and the training loss) is available at \url{https://github.com/henrychan0719/Swin-TransKalman}.
\end{itemize}

\bibliography{swin_tk_refs}

\end{document}